\documentclass[conference]{IEEEtran}
\IEEEoverridecommandlockouts

\usepackage{cite}
\usepackage{amsmath,amssymb,amsfonts}
\usepackage{algorithmic}
\usepackage{graphicx}
\usepackage{textcomp}
\usepackage{xcolor}
\usepackage{booktabs}
\usepackage{array}
\usepackage{floatrow}
\usepackage{multirow}
\usepackage[hidelinks]{hyperref}
\usepackage{bbm}
\usepackage{xurl}
\newfloatcommand{capbtabbox}{table}[][\FBwidth]
\newtheorem{definition}{Definition}
\newtheorem{example}{Example}
\def\BibTeX{{\rm B\kern-.05em{\sc i\kern-.025em b}\kern-.08em
    T\kern-.1667em\lower.7ex\hbox{E}\kern-.125emX}}
\begin{document}

\title{Quantitative Competency Referential Alignment for Curriculum-Labor Market Analysis}

\author{\IEEEauthorblockN{Amine Boulahmel}
\IEEEauthorblockA{\textit{University of Rennes - IRISA laboratory}\\
Rennes, France \\
amine.boulahmel@irisa.fr}
\and
\IEEEauthorblockN{Gr\'{e}gory Smits}
\IEEEauthorblockA{\textit{IMT Atlantique - Lab-STICC}\\
Brest, France \\
gregory.smits@imt-atlantique.fr}
}

\maketitle

\begin{abstract}
Competency-based approaches structure curricula around the competences students are expected to acquire, yet competency referentials remain largely informal, heterogeneous, and difficult to compare quantitatively. This limits the ability of institutions to assess whether prescribed curricula remain aligned with the competences emerging from professional practice. This paper introduces a formal representation of competency referentials as problem--resource structures, capturing both the contextual nature of competences and the combinatorial role of resources in problem resolution. Building on this representation, we define quantitative indicators for comparing prescribed and operational competency referentials. The proposed alignment architecture reconstructs institutional referentials from open educational and occupational data, infers operational referentials from job-offer descriptions, and compares them through a common formal representation. The pipeline is instantiated on multiple programs from the French open data ecosystem, and a longitudinal case study illustrates how the proposed indicators characterize the temporal evolution of curriculum--labor market alignment. Robustness analyses across alternative semantic embedding backends show that the principal coverage and necessity indicators remain stable under implementation changes.
\end{abstract}

\section{Introduction}

Competency-Based Approaches (CBA) structure educational programs around explicitly defined competences. However, competency referentials remain largely informal, heterogeneous, and independently developed, making objective comparison between educational programs, occupational standards, and evolving labor-market requirements difficult. Existing approaches primarily rely on qualitative analyses or semantic matching techniques that identify correspondences between competency descriptions but provide limited support for quantitatively characterizing their structural similarities, differences, and temporal evolution.

We propose a quantitative referential alignment pipeline for comparing institutional competency referentials with competencies inferred from professional practice. The pipeline structures competencies extracted from open educational data and real-world job offers into comparable referentials, enabling objective analyses of curriculum alignment between academic training and labor-market demands. It is designed to be applicable to any French higher education program, provided a representative corpus of job, apprentice, or internship offers is available. Being grounded on theoretical bases of CBA, the formalism and analytical metrics are independent of the specific French open data ecosystem and can be instantiated on other Competency Referentials (CR) provided that the description of its competencies can be represented within the proposed formal model.

The contribution of this work is a quantitative referential alignment architecture composed of three complementary components: (i) a formal representation of competency referentials, (ii) a referential alignment process that transforms heterogeneous educational and occupational descriptions into a common representation, and (iii) a set of quantitative contrastive analyses for curriculum alignment. The empirical study demonstrates the applicability of this architecture to higher education competency referentials.

The remainder of the paper is organized as follows. Section~\ref{sec:background} reviews related work, Section~\ref{sec:formal-CR} introduces the formal model and associated metrics, and Section~\ref{sec:expriment} presents an empirical application based on French higher education data.

\section{Background and Positioning}
\label{sec:background} 
Tardif~\cite{Tardif2006} provides the most operational foundation of the notion of competence. A competence is characterized as a “complex know-how-in-action” that mobilizes and combines internal and external resources within a family of situations. This definition captures two properties essential for a computational skill model: (i) skills are goal-oriented and situated in a problem context, and (ii) their execution depends on the selective mobilization of relevant resources.\\
 What is missing is a formalization that treats a CR as a set of context-sensitive problem--resource relations, with an explicit decision function for problem solvability and explicit notions of necessity and sufficiency of resource sets. Without such a formalization, two limitations persist. First, existing CRs cannot be analyzed at the level of their resource structure. Curriculum-oriented models (e.g., \cite{CC2020,CS2023}) represent competences textually and hierarchically as combinations of knowledge, skills, and dispositions, but do not formalize how resources combine to solve families of problems. Ontology-based models \cite{paquette2007ontology,sitthisak2009ontology} support reasoning over semantic relations such as prerequisite or refinement, but treat competences as attribute-rich entities rather than as necessary, or sufficient combinations of resources, which leaves no formal basis for reasoning about which resources a competence actually requires versus merely lists. Knowledge- and learning-space approaches \cite{heller2013recent} offer combinatorial rigor but target epistemic states rather than goal-directed competences. None of these strands defines resource-centric decision functions for problem solvability, or algebraic operations over competencies, which is precisely the gap a formal CR model must close before any systematic analysis of resource roles becomes possible.

Second, existing comparison methods cannot evaluate competence referentials at the resource level. Semantic alignment approaches compare competency descriptions via text processing, ontology matching, or embeddings \cite{Paquette2021CompetencyOntology}, identifying overlapping themes or coverage gaps, but treat competencies as textual artifacts without examining the resource structures behind them. Structural approaches model competencies as graph nodes and apply metrics such as graph edit distance \cite{Gao2010GraphEditDistance}, but operate on competences as atomic units~\cite{Mislevy2012ECD}, ignoring the internal combinatorial structure of their resources. As a result, no existing method can determine whether one CR's operational capability is weaker, stronger, redundant, or incompatible with another---only whether labels, coverage, or relations differ. This is the second gap motivating our formalization: comparing CRs in a way that is grounded in resource necessity, sufficiency, and importance, rather than textual or graph-level proximity alone.

Existing approaches compare competency descriptions, ontology concepts, or graph structures. In contrast, the proposed architecture compares the internal resource organization of competency referentials through formally defined necessity, sufficiency, and importance relations.

\section{Formal representation of a CR}
\label{sec:formal-CR}





\begin{table}[ht!]
    \centering
    \begin{tabular}{c|c|c || c|c|c}
    Comp. & Pbs. & Resources & Comp. & Pbs. & Resources\\
    \hline
    $c_1$ & $p_1$ & $\{r_1,r_2\}$&$c_4$ & $p_3$ & $\{c_1,c_2\}$\\
    $c_2$ & $p_2$ & $\{r_2,r_3\}$& $c_4$ & $p_4$ & $\{c_1,c_2\}$\\
    $c_3$ & $p_3$ & $\{c_1,r_4\}$& $c_5$ & $p_5$ & $\{r_5,r_6,r_7\}$\\

    \end{tabular}
    \caption{Toy set of competences}
     \label{tab:exCompFrame}
\end{table}

The proposed formalization models a competency referential as a collection of competences. In line with Tardif's definition~\cite{Tardif2006}, a competence links families of professional problems to the resources required to address them. We first introduce the mathematical objects underlying this representation before defining the relations and properties used throughout the remainder of the paper.

Let us denote by $\mathcal P$ the whole set of problems characterizing a professional context, and $\mathcal R$ the set of resources. A competence, say $c$, is viewed as a functional unit expressing a capability of mobilizing a subset of resources to solve a family of problems.
\begin{definition}
Formally, a \textbf{competence} $c$ is defined by a pair $c: ( p, r)$ where $p \in \mathcal P$ and $r \subseteq \mathcal R$. It represents that addressing the family of problems $p$ requires the mobilization of the resource set $r$.$\diamond$ 
\end{definition}

Such a problem-solvability relation is represented by a decision function \(\delta:2^R\times P\rightarrow\{0,1\}\), where \(\delta(r,p)=1\) states that mobilizing \(r\subseteq R\) is sufficient to address \(p\). Here, \(\delta\) deliberately abstracts from the lower-level execution semantics by which resources transform a problem state into a goal state; these semantics are not required for the referential-level comparisons considered in this work.

Combining the fact that problems are inherently governed by a hierarchical structure of complexity and that competencies are acquired incrementally, relations also link competencies. From an education point of view, such relations may express prerequisites implying an acquisition order. In a professional context, they model hierarchies of tasks often aligned with a taxonomy of job positions. A generic composition relation is considered in this work to model the possible recursive definition of competences.

\begin{definition}
A \textbf{composition relation} from competence $c: (p, r)$ to $c':( p', r')$ is denoted by $c \succ c'$ and expresses the fact that to address $p$ competence $c$ mobilizes, possibly among others, the resources associated to $c'$, i.e. $r \supseteq r'$.$\diamond$
\end{definition}

It is also generally assumed~\cite{harzallah2005analysis,paquette2007ontology} that the same subset of resources may be mobilized to solve different problems and, conversely, different subsets of resources may be relevant to solve the same problem. This assertion leads to the following definition of a CR.

\begin{definition}
From a set of competences $\mathcal C$, an acyclic directed graph can be built to represent its underlying {\bf competences framework} (CR) $\mathcal F$ where $\mathcal F: \langle C, A \rangle$, where $A$ is a set of arcs of the form $(c',c)$ in case $c \succ  c'$.$\diamond$
\end{definition}

\begin{example}
Table~\ref{tab:exCompFrame} gives a toy example of a mapping between competences, their resources, and the families of problems they make it possible to address.$\diamond$ 
\end{example}

Considering the proposed formalization of a CR, it is now essential to determine the role of each resource and subset of resources in problem resolution. Simply associating, possibly several, sets of resources to a problem does not clarify whether these resources are indispensable, optional, or interchangeable. To properly evaluate the contribution of individual or grouped resources to a problem's solution, we rely two foundational properties: necessity and sufficiency of a set of resources to state competence acquisition. These properties allow us to formally distinguish between resources that are always required across all successful problem resolutions and those that alone are capable of producing a solution under minimal conditions. They provide the backbone for analyzing resource dependencies and help characterize the minimal, critical, or redundant structure of a competence. 
On the basis of the evaluation function $\delta$, we define two properties:
\begin{definition}
    A set $r \subseteq R$ is necessary to solve $p \in P$ if and only if:
    \begin{equation}
        \forall r' \in 2^R: \delta(r',p) = 1 \implies \delta(r'\setminus r, p) = 0
        \label{eqn:resource-necessity}
    \end{equation}
    The set of necessary resources to solve a family of problems $p$ is denoted by $nec(p)$.$\diamond$
\end{definition}
Equation \ref{eqn:resource-necessity} states that whenever $p$ is solvable, removing $r$ from any working set of resources makes $p$ unsolvable, which means $r$ is always needed. The necessary-resource set is uniquely characterized as the resources shared by all successful resource sets:
\begin{equation}
    nec(p)=\bigcap_{\substack{r'\subseteq R\\\delta(r',p)=1}}r'.
    \label{eqn:necessary-resources}
\end{equation}
\begin{definition}
    A set $r \subseteq R$ is sufficient to solve $p \in P$ if and only if:
    \begin{equation}
        \delta(r,p) = 1 \wedge \forall r' \subset r, \delta(r', p) = 0.
        \label{eqn:resource-sufficiency}
    \end{equation}
\end{definition}

A family of problems $p$ may have several sets of sufficient resources. The multiset of sufficient resources for p is denoted $suff(p)$. Equation \ref{eqn:resource-sufficiency} states that any set of $suff(p)$ is a minimal working set of resources that solves $p$, and removing any part of it makes the problem unsolvable (i.e., a minimal sufficient set).


\begin{example}
According to Equations~\ref{eqn:resource-necessity} et~\ref{eqn:resource-sufficiency}, and considering the toy competency referential from Table~\ref{tab:exCompFrame}, Table~\ref{tab:necessary-sufficient-resources} details how necessary and sufficient sets of resources characterize the different competences.$\diamond$

    \begin{table}[ht]
        \caption{Necessary and sufficient resources for each problems family}
        \label{tab:necessary-sufficient-resources}
        \begin{tabular}{c | c | c}
            Pbs. & Necessary resources& Sufficient resources\\
            \hline
            $p_1$ &  $\{r_1, r_2\}$ & $\{\{r_1, r_2\}\}$ \\
             $p_2$ &  $\{r_2, r_3\}$ & $\{\{r_2, r_3\}\}$ \\
            $p_3$ &  $\{r_1, r_2\}$ & $\{\{r_1, r_2, r_3\},\{r_1, r_2, r_4\}\}$ \\
            $p_4$ &  $\{r_1, r_2, r_3\}$ & $\{\{r_1, r_2, r_3\}\}$ \\
            $p_5$ &  $\{r_5, r_6, r_7\}$ & $\{\{r_5, r_6, r_7\}\}$ \\
        \end{tabular}
    \end{table}
    
\end{example}

\subsection{Analytical Metrics}

A CR, say $\mathcal{B}$, formally characterizes which resources are necessary or sufficient to address each family of problems. While these properties describe the logical role of resources, they do not quantify their relative importance within the referential as a whole. To support quantitative analyses and subsequent comparisons between competency referentials, each resource is therefore assigned a degree reflecting its contribution across the different problem families composing the referential.
As explained in~\cite{nedelkoska2019skill}, a key quantitative feature of a resource is its genericity. A high level of genericity means that a resource is transferable and can be applied to different types of problems. Oppositely, a low level of genericity indicates that a resource is specific to one type of problem. 
In addition to transferability, another key feature to consider is the importance of the resource in different contexts where it is relevant.
A measure is now introduced to quantify the degree of importance (transferability and necessity) of a resource within a given CR.

\begin{definition}
    The {\bf degree of a resource} say $r$ in a base $\mathcal B$ is denoted by $w_{\mathcal B}(r)$ and computed with the measure $w_{\mathcal B} : R \rightarrow [0,1]$ as follows:
  \begin{equation}
    \begin{aligned}
    w_{\mathcal B}(r) &= (1-\epsilon) \times \frac{\sum_{p\in\mathcal B} \mathbbm{ 1}_{nec(p)}(\{r\})}{|\mathcal B|} +\\
    & \quad \quad\epsilon \times \frac{\sum_{p\in\mathcal B} \max_{R \in suff(p)} \mathbbm{1}_{R}(\{r\})}{|\mathcal B|},
    \end{aligned}
    \label{eqn:resource-weight}
   \end{equation}
    where $|\mathcal B|$ is the number of distinct problem families composing $\mathcal B$, and $\mathbbm{1}_A$ is the indicator function:
    \[
        \mathbbm{1}_A : X \to \{0,1\},
    \]
    \[
        \mathbbm{1}_A(x) =
        \begin{cases}
            1, & \text{if } x \in A, \\
            0, & \text{if } x \notin A.
        \end{cases}
    \]
    $\epsilon$ is chosen such that \(0<\epsilon<\frac{1}{(|B|+1)}\), to ensure that an additional occurrence in a necessary-resource set outweighs any possible difference in sufficient-resource occurrences. We use \(\epsilon=0.01\), satisfying this condition for the referentials considered here. Hence, \(w_B\) acts as an \(\epsilon\)-approximation of a lexicographic ordering, prioritizing necessity frequency over sufficiency frequency.
\end{definition}


\begin{example}[Computation of resource degrees]

Using \( \epsilon = 0.01 \), Table~\ref{tab:resource-degree-example} shows the degree of the resources appearing in the CR described in Table~\ref{tab:necessary-sufficient-resources}. Regarding $r_1$ for instance, $w_{\mathcal B}(r_1) = (1-\epsilon) *\frac{3}{5} + \epsilon * \frac{4}{5} = 0.602$.

\begin{table}[ht]
    \centering
    \begin{tabular}{c| c|c|c|c|c|c|c}
    Resources & $r_1$ & $r_2$ &$r_3$ &$r_4$ &$r_5$ &$r_6$ &$r_7$\\
    \hline
    $w_{\mathcal B}(r)$ &0.602 & 0.8 & 0.402 &0.002 &0.2 &0.2 & 0.2 \\
    \end{tabular}
    \caption{Resource degrees for the toy example}
    \label{tab:resource-degree-example}
\end{table}

\end{example}
\section{Quantitative Referential Alignment Pipeline}
\label{sec:expriment}

Quantitative referential alignment has become a critical issue in education and workforce research, as numerous studies have shown persistent misalignments between the competencies prescribed by educational referentials and those required in professional practice~\cite{ceq2018insights,oecd2019skills}. This assertion is in line with a well-established body of research that highlights the distinction between prescribed work and actual work activity, which shows that formal descriptions of tasks and skills systematically underestimate the adaptive, situated, and evolving nature of professional practice \cite{dejours1998travail,leplat2006activity}.
\subsection{Methodology}

\begin{figure*}[ht]
    \centering
    \includegraphics[width=0.87\linewidth]{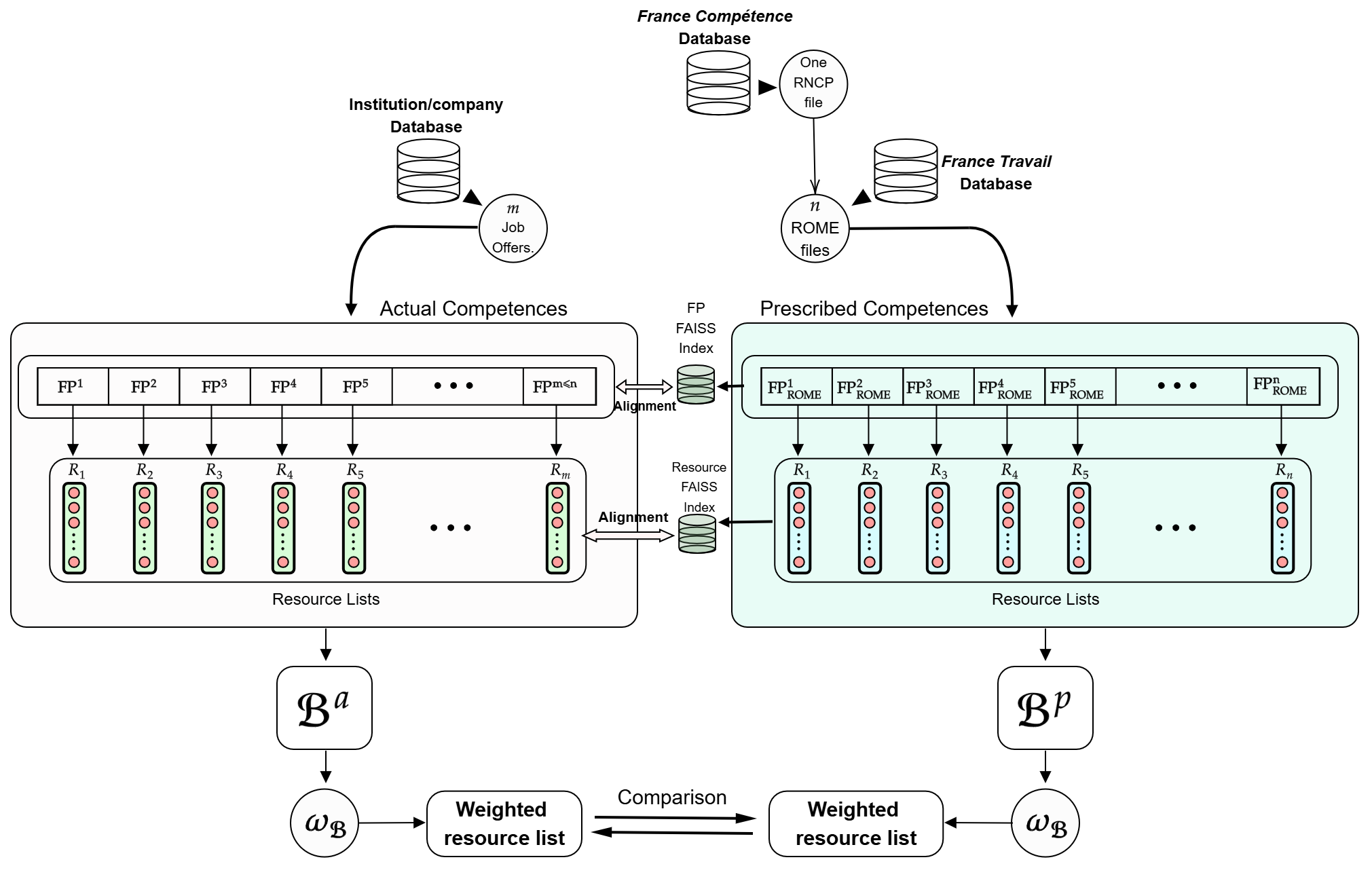}
    \caption{Reference architecture for quantitative competency referential alignment between educational and occupational referentials.}
    \label{fig:contrastive-analysis-pipeline}
\end{figure*}

\subsubsection{Prescribed CR Construction}

In France, any official higher education program is registered in a repository called \textit{Répertoire National des Certifications Professionnelles} (RNCP)~\footnote{\url{https://www.francecompetences.fr/}} and is associated with an identifier, an RNCP code. 
An RNCP file generally contains a very coarse description of the competencies targeted by the program. However, each RNCP file is linked to several entries in another public repository maintained by the French Ministry of Labor, the ROME repository\footnote{\url{https://candidat.francetravail.fr/metierscope/}}. Each ROME file acts as an institutional view of a more structure competence, associating a family of problems and a list of resources needed to solve them. 
Given an RNCP code, the associated ROME files are thus used to reconstruct the prescribed competency referential. Each ROME file defines one competence linking a family of professional problems to its associated resources.

As illustrated in figure~\ref{fig:contrastive-analysis-pipeline}, ROME files associated to an input RNCP code are used to built the prescribed CR, denoted hereafter by $\mathcal B^p$. It involves as many competences as there are ROME files associated to the studied curriculum or, more precisely, its associated RNCP code.

In the empirical instantiation, resource necessity is interpreted declaratively: resources prescribed by the institutional referential for a problem family are treated as its prescribed necessary resources. This operationalization concerns the referential representation and should not be interpreted as an experimental verification of necessity through observed problem-solving executions.

\subsubsection{Operational CR Construction}

While an RNCP code initiates the construction of the prescribed CR, the operational CR is built from a list of job or internship offers proposed by companies. Figure~\ref{fig:contrastive-analysis-pipeline} shows that this corpus goes through a three-step pipeline and ends up as an operational CR denoted by $\mathcal B^a$ that can then be compared with the institutionally prescribed CR $\mathcal B^p$:

\textbf{Step 1}~An LLM model, {\it llama3} here, is prompted to create a JSON file for each job offer containing an anonymized description of the task and the list of mentioned skills. Each JSON file provides an empirical problem–resource association, linking a family of problems to address (i.e., the task) with the resources explicitly required or mentioned by the employer. These declarative associations instantiate the operational referential representation; they do not constitute direct observations of the underlying problem-solving relation \(\delta\).

\textbf{Step 2}~As a given problem or resource may be linguistically described in different ways, each family of problems and resources extracted from the job offers is embedded into a semantic space and then aligned with those stored in the ROME registry. Comparing embedding models is out of the scope of this paper; the {\it nomic-embed} embedding model, served through Ollama, is used to generate dense vector representations of problem families and resources. 

\textbf{Step 3}~Finally, the actual competency referential $\mathcal B^a$ is built as a graph-structured aggregation of all the competences descriptions.

\subsubsection{Comparative analysis}
The pipeline described previously leads to two CRs, namely $\mathcal B^p$ and $\mathcal B^a$, that correspond respectively to an institutional and actual competence-based description of a given professional context. The focus of the conducted experiments is to perform a contrastive analysis of these two referentials. 

These two CRs are compared on the basis of the resources they involve. One denotes by $\mathcal R^p$ and $\mathcal R^a$ the union-set of the resources attached to the different competences forming $\mathcal B^p$ and $\mathcal B^a$, respectively. 
To compare these two referentials beyond simple resource overlap, each resource is first assigned the degree defined by Equation~\eqref{eqn:resource-weight}, reflecting its importance within the corresponding competency referential. These resource degrees constitute the elementary quantities from which higher-level analytical indicators are derived. Some indicators characterize the internal organization of a single referential, whereas others quantify the similarities and differences between two referentials. 
Table~\ref{tab:binary-operators} summarizes these metrics together with the analytical questions they address.

\label{par:binary-op}

\begin{table*}[t]
\centering
\caption{Metrics for contrastive analysis between competency referential.}
\label{tab:binary-operators}

\renewcommand{\arraystretch}{1.3}
\setlength{\tabcolsep}{4pt}
\scriptsize

\resizebox{\textwidth}{!}{
\begin{tabular}{
>{\raggedright\arraybackslash}p{0.10\textwidth}
>{\raggedright\arraybackslash}p{0.32\textwidth}
>{\raggedright\arraybackslash}p{0.15\textwidth}
>{\raggedright\arraybackslash}p{0.43\textwidth}
}

\toprule
\textbf{Dimension} &
\textbf{Analytical question} &
\textbf{Metric / Indicator} &
\textbf{Formal definition} \\
\midrule


Structure &
How concentrated is the importance distribution? &
Gini coefficient &
$
\mathrm{Gini}(\mathcal{B})
=
\displaystyle
\frac{\sum_{i,j} |w_{\mathcal B}(r_i) - w_{\mathcal B}(r_j)|}
{2 n \sum_i w_{\mathcal B}(r_i)}
$ \\ 

&

How diversified is the importance distribution? &
Shannon entropy &
$
\left\{
\begin{array}{cc}
  \mathrm{Ent}(\mathcal{R_B})
=
- \sum_{r \in \mathcal R}
p(r)\log p(r),   &  \\
  p(r)
=
\frac{w_{\mathcal B}(r)}{\sum_{r'} w_{\mathcal B}(r')}   & 
\end{array}
\right.
$
\\[1.6em]
\midrule

Coverage &
Do the referentials cover the same resources? &
Jaccard similarity &
$\displaystyle
J(\mathcal B^p,\mathcal B^a)=
\frac{|\mathcal R^a\cap\mathcal R^p|}
{|\mathcal R^a\cup\mathcal R^p|}
$ \\

&
How much of one referential is represented in the other? &
Coverage ratio &
$\displaystyle
\mathrm{Cov}(\mathcal B^p\!\rightarrow\!\mathcal B^a)=
\frac{|\mathcal R^a\cap\mathcal R^p|}
{|\mathcal R^p|}
$ \\

&
Are discrepancies concentrated on important resources? &
Weighted Jaccard &
$\displaystyle
\mathrm{WJ}(\mathcal B^p,\mathcal B^a)=
\frac{
\sum_{r\in\mathcal R^a\cap\mathcal R^p}
\min(w_{\mathcal B^p}(r),w_{\mathcal B^a}(r))
}{
\sum_{r\in\mathcal R^a\cup\mathcal R^p}
\max(w_{\mathcal B^p}(r),w_{\mathcal B^a}(r))
}
$ \\

\midrule
Importance &
Are the most important resources preserved? &
Weighted coverage &
$\displaystyle
\mathrm{WCov}(\mathcal B^p\!\rightarrow\!\mathcal B^a)=
\frac{
\sum_{r\in\mathcal R_{\mathcal B^p}\cap\mathcal R_{\mathcal B^a}}
w_{\mathcal B^p}(r)
}{
\sum_{r\in\mathcal R_{\mathcal B^p}} w_{\mathcal B^p}(r)
}
$\\


&
Which resources are missing and how important are they? &
Missing importance mass &
$\displaystyle
\mathrm{Miss}(\mathcal B^p\setminus\mathcal B^a)=
\sum_{r\in\mathcal R_{\mathcal B^p}\setminus\mathcal R_{\mathcal B^a}}
w_{\mathcal B^p}(r)
$ \\

&
Do shared resources receive similar importance? &
Mean absolute degree shift &
$\displaystyle
\Delta_{\mathrm{mean}}(\mathcal B^p,\mathcal B^a)=
\frac{1}{|\mathcal R_{\mathcal B^p}\cap\mathcal R_{\mathcal B^a}|}
\sum_{r\in\mathcal R_{\mathcal B^p}\cap\mathcal R_{\mathcal B^a}}
\lvert w_{\mathcal B^p}(r)-w_{\mathcal B^a}(r)\rvert
$ \\

&
Is misalignment driven by omission or re-weighting? &
Reweight - omission ratio &
$\displaystyle
\mathrm{ROR}(\mathcal B^p,\mathcal B^a)=
\frac{
\sum_{r\in\mathcal R_{\mathcal B^p}\cap\mathcal R_{\mathcal B^a}}
\lvert w_{\mathcal B^p}(r)-w_{\mathcal B^a}(r)\rvert
}{
\sum_{r\in\mathcal R_{\mathcal B^p}\setminus\mathcal R_{\mathcal B^a}}
w_{\mathcal B^p}(r)
}
$ \\




\midrule
Nec. / Suff. &
Are necessary resources preserved across referentials? &
Necessary resource coverage &
$\displaystyle
\mathrm{NecCov}(\mathcal B^p\!\rightarrow\!\mathcal B^a,p)=
\frac{
|\mathrm{nec}_{\mathcal B^p}(p)\cap\mathcal R_{\mathcal B^a}|
}{
|\mathrm{nec}_{\mathcal B^p}(p)|
}
$ \\


\bottomrule
\end{tabular}
}
\end{table*}

The quantitative metrics characterize and compare competency referentials. Organized by analytical dimension, these metrics quantify complementary aspects of referential organization and alignment, including structural concentration, resource coverage, importance preservation, and necessity preservation. Together, they provide a quantitative basis for both intrinsic characterization of a single competency referential and contrastive analysis between prescribed ($\mathcal B^p$) and operational ($\mathcal B^a$) competency referentials.

\subsection{Use Case: Longitudinal analysis}
\begin{table*}[t]
\centering
\caption{Global comparison indicators across the RNCP programs instantiated in the proposed pipeline.}
\label{tab:multi-rncp-summary}
\renewcommand{\arraystretch}{1.15}
\scriptsize
\begin{tabular}{lrrrrrrrrrrr}
\toprule
RNCP & Offers & Cov & Jacc & W-Cov & W-Jacc & Miss & $\Delta$ & ROR & Gini & Ent & NecCov \\
\midrule
RNCP~35781 & 66 & 0.370 & 0.345 & 0.396 & 0.016 & 31.875 & 0.299 & 0.639 & 0.403 & 4.037 & 0.399 \\
RNCP~38637 & 103 & 0.747 & 0.747 & 0.768 & 0.041 & 13.200 & 0.222 & 3.128 & 0.436 & 4.905 & 0.783 \\
\bottomrule
\end{tabular}
\end{table*}

Experiments have been conducted for two computer sciences programs delivered in two different engineering schools in France. These programs have been used simply because a corpus of job offers was available. Table~\ref{tab:multi-rncp-summary} gives some indicators of the comparison between the reconstructed institutional and labor market CRs. 

The two programs exhibit distinct alignment profiles: RNCP 35781 shows moderate resource overlap, whereas RNCP 38637 presents substantially higher coverage and necessity preservation. Since RNCP 35781 is the only program with a continuous four-year corpus, the reminder of the analysis focuses on its longitudinal evolution but all the materials and analyses are available in a public repository (section~\ref{sec:reproducibility}).


 Unlike the global indicators reported in Table~\ref{tab:multi-rncp-summary}, this longitudinal analysis makes it possible to observe how curriculum--labor market alignment evolves as professional demand changes.
The RNCP program 35781 is linked to four ROME files: \href{https://candidat.francetravail.fr/metierscope/fiche-metier/M1802/expert-experte-systemes-et-reseaux-informatiques}{M1802 - Expertise and support in information systems}, \href{https://candidat.francetravail.fr/metierscope/fiche-metier/M1806/consultant-fonctionnel-consultante-fonctionnelle-des-systemes-information}{M1806 - Consulting and project management in information systems}, \href{https://candidat.francetravail.fr/metierscope/fiche-metier/M1804/ingenieur-ingenieure-telecoms}{M1804 - Telecommunications network studies and development} and \href{https://candidat.francetravail.fr/metierscope/fiche-metier/M1805/developpeur-developpeuse-informatique}{M1805 - IT research and development}. $\mathcal B^p$ thus contains four competences, so four families of problems, and involves 122 distinct resources.

The operational CR $\mathcal B^a$, built from the 66 apprentice offers, is aligned with the four families of problems described in the prescribed CR ($\mathcal B^p$), to lead to the following distribution of the 66 (recall that a competence is extracted from each offer):  12 with {\it M1802}, 4 with {\it M1806}, 12 with {\it M1805} and 38 with {\it M1804}. $\mathcal B^a$ contains 48 distinct resources.

The following section analyzes the longitudinal comparison from global alignment metrics to profile- and resource-level interpretations.

\section{Findings and discussion}
\label{sec:findings}

\begin{table*}[ht!]
\centering
\caption{Longitudinal contrastive indicators between the prescribed ROME referential $\mathcal{B}^p$ and the job-offer referentials $\mathcal{B}^a_t$ observed over time (2022--2025).}
\label{tab:contrastive-longitudinal}
\renewcommand{\arraystretch}{1.15}
\begin{tabular}{lcccccccccc}
\toprule
\textbf{Comparison} &
\multicolumn{4}{c}{\textbf{Coverage}} &
\multicolumn{3}{c}{\textbf{Importance}} &
\multicolumn{2}{c}{\textbf{Structure}} &
\multicolumn{1}{c}{\textbf{Nec.}} \\
\cmidrule(lr){2-5} \cmidrule(lr){6-8} \cmidrule(lr){9-10} \cmidrule(lr){11-11}
&
Cov &
Jacc &
W-Cov &
W-Jacc &
Miss &
$\Delta$ &
ROR &
Gini$_{\mathcal{B}^a}$ &
Ent$_{\mathcal{B}^a}$ &
NecCov \\
\midrule

$\mathcal{B}^{p}$ vs $\mathcal{B}^a_{2022}$ &
0.390 &
0.368 &
0.427 &
0.010 &
30.2 &
0.309 &
0.726 &
0.289 &
4.255 &
0.432 \\

$\mathcal{B}^{p}$ vs $\mathcal{B}^a_{2023}$ &
0.286 &
0.268 &
0.308 &
0.006 &
36.5 &
0.307 &
0.437 &
0.292 &
3.998 &
0.309 \\

$\mathcal{B}^{p}$ vs $\mathcal{B}^a_{2024}$ &
0.412 &
0.379 &
0.436 &
0.030 &
29.8 &
0.286 &
0.720 &
0.583 &
3.846 &
0.437 \\

$\mathcal{B}^{p}$ vs $\mathcal{B}^a_{2025}$ &
0.390 &
0.364 &
0.412 &
0.017 &
31.0 &
0.294 &
0.673 &
0.448 &
4.049 &
0.417 \\

\bottomrule
\end{tabular}
\end{table*}

\subsection{Longitudinal evolution of the alignment indicators}
\label{sec:findings-global}

\textbf{To what extent do prescribed and operational competency referentials remain aligned over time?}

Table~\ref{tab:contrastive-longitudinal} reports the evolution of the principal alignment indicators between the prescribed ROME competency referential and the operational apprenticeship referentials over the 2022--2025 observation period. The interpretation focuses on the coverage and necessity indicators, which are shown to be robust to the choice of semantic embedding backend in Section~\ref{sec:eval-robustness}; Weighted Jaccard and $\Delta$, which are more sensitive to this choice, are interpreted as complementary indicators.

Across all years, coverage ranges from $0.286$ to $0.412$, while Jaccard similarity varies between $0.268$ and $0.379$, indicating that only part of the prescribed competency space is represented within the operational referentials reconstructed from apprenticeship job offers. Weighted coverage follows a similar evolution ($0.308$--$0.436$): only 31\% to 44\% of the importance mass of the prescribed referential is carried by resources that also appear in the operational referentials. Since weighted coverage remains slightly above raw coverage every year, the preserved resources tend to be among the more important prescribed ones. In contrast, weighted Jaccard remains consistently low ($0.006$--$0.030$), indicating that although the prescribed and operational referentials share a number of resources, they assign substantially different relative importance to those shared resources. Consequently, the observed discrepancy concerns both the extent of shared competency resources and the way these shared resources are prioritized.

After a temporary decline in 2023, all overlap indicators increase in 2024, where the highest values are observed ($\mathrm{Cov}=0.412$, $\mathrm{Jacc}=0.379$, $\mathrm{W\text{-}Cov}=0.436$, $\mathrm{W\text{-}Jacc}=0.030$). This indicates that the operational referential reconstructed from apprenticeship job offers becomes more closely aligned with the prescribed referential than in previous years, both in terms of represented resources and their associated importance. From a curriculum-alignment perspective, this corresponds to a reduction in the discrepancy between the institutional description of the targeted professional context and its operational description inferred from apprenticeship opportunities. In 2025, coverage remains comparatively high ($\mathrm{Cov}=0.390$, $\mathrm{Jacc}=0.364$, $\mathrm{W\text{-}Cov}=0.412$), although weighted Jaccard decreases to $0.017$, indicating that the overall level of referential overlap is largely maintained while differences in the relative prioritization of shared resources become more pronounced again.

Overall, alignment varies over time, peaking in 2024 before slightly declining in 2025. Similar raw and weighted coverage trajectories indicate that this evolution is not solely attributable to the weighting procedure.

\textbf{Do shared resources receive similar importance over time?}

Beyond resource overlap, Table~\ref{tab:contrastive-longitudinal} reports the mean absolute importance shift $\Delta$, which quantifies differences in the relative importance assigned to shared resources. Across the observation period, $\Delta$ remains relatively stable, varying only between $0.286$ and $0.309$. The lowest importance shift is observed in 2024 ($\Delta=0.286$), which would mean that 2024 combines the greatest referential overlap with the smallest differences in the relative importance assigned to shared resources. However, Section~\ref{sec:eval-robustness} shows that this indicator is comparatively sensitive to the semantic embedding backend; this observation should therefore be interpreted as a suggestive indication of increased agreement in resource importance rather than as a robust longitudinal trend. A slight increase is observed again in 2025 ($\Delta=0.294$), indicating a modest divergence in importance attribution while remaining below the levels observed in 2022 and 2023.
While these aggregate indicators quantify the magnitude of the observed alignment variations, they do not explain which resources are responsible for them. The following analyses therefore progressively decompose the longitudinal evolution of resource importance within the two compared CRs ($\mathcal{B}^p$ and $\mathcal{B}^a$). To make this analysis more explicit, the resources have been grouped into four thematic categories: {\it Artificial Intelligence/Data}, {\it Communication/Collaboration}, {\it Software Development}, and {\it Systems and Networks}.

\subsection{Explaining the longitudinal changes}
\label{sec:findings-explanation}
\begin{figure}
    \centering
    \includegraphics[width=\linewidth]{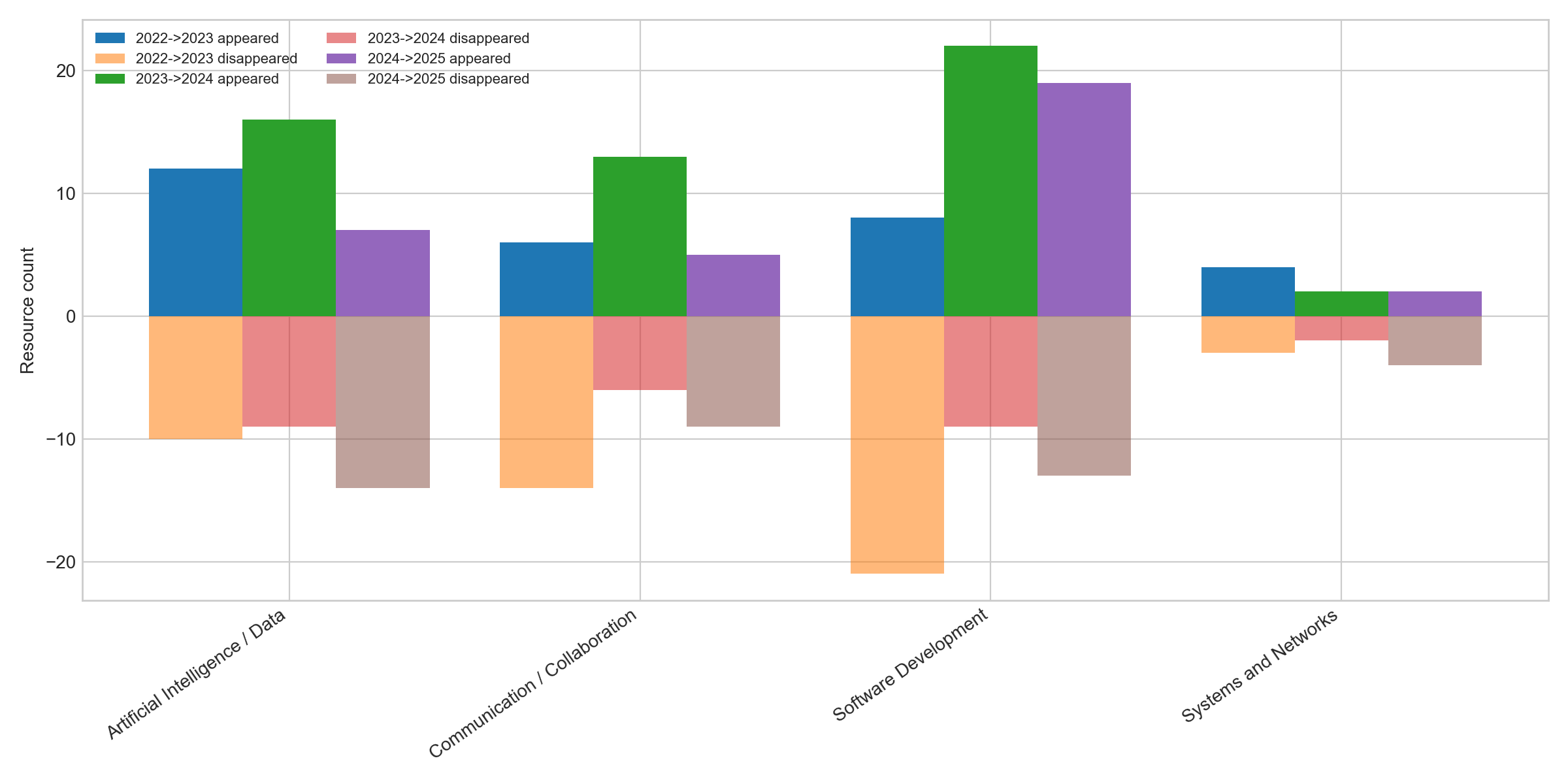}
    \caption{Number of competency resources appearing and disappearing within each resource category across consecutive yearly transitions of the operational referential. Positive bars correspond to newly introduced resources, whereas negative bars correspond to resources no longer represented.}
    \label{fig:profile_appeared_disappeared_by_transition}
\end{figure}

\begin{figure*}
    \centering
    \includegraphics[width=\linewidth]{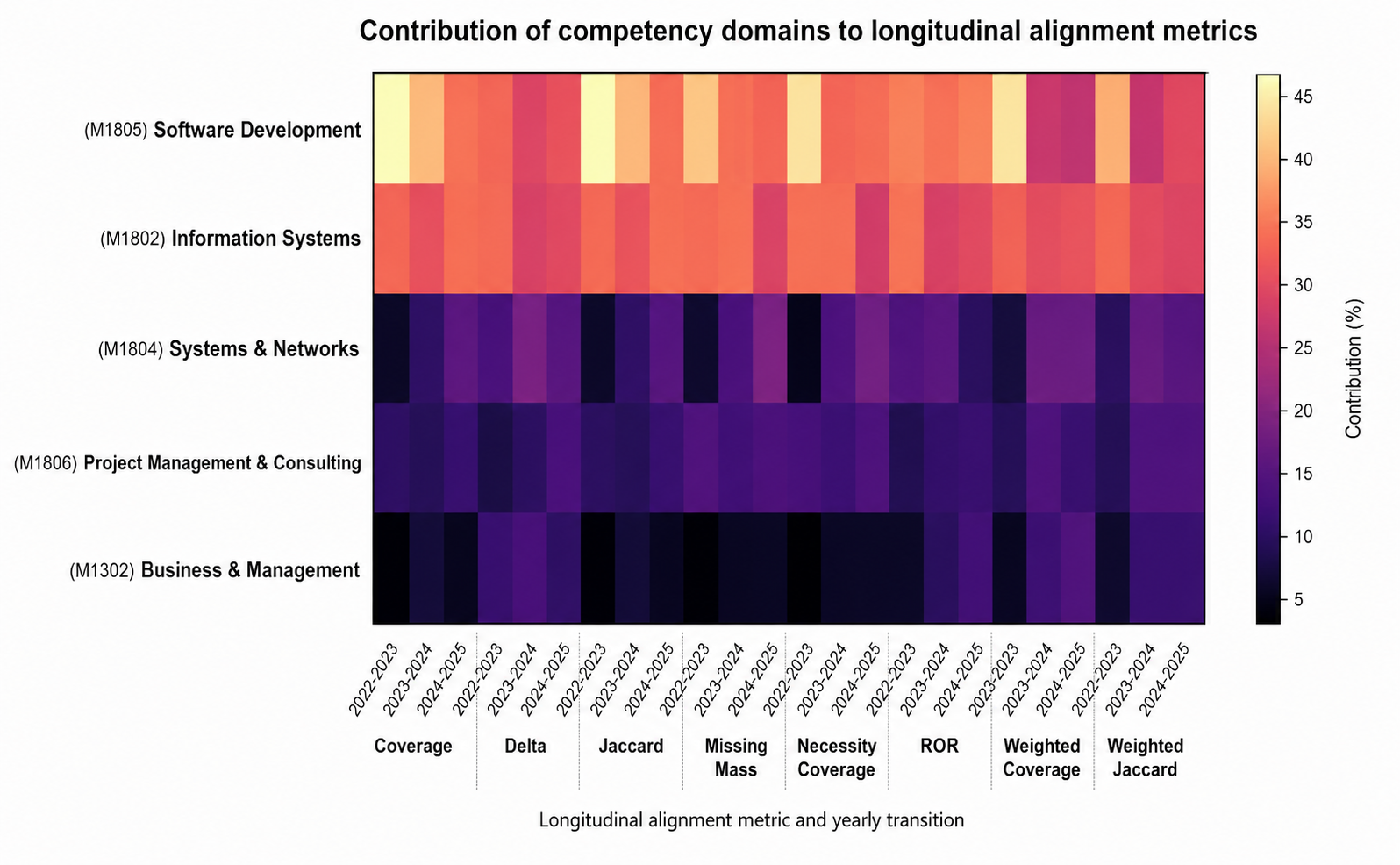}
    \caption{Contribution analysis illustrating how changes are distributed across problem families throughout the observation period.}
    \label{fig:hca_problem_family_heatmap}
\end{figure*}

\begin{figure}
    \centering
    \includegraphics[width=\linewidth]{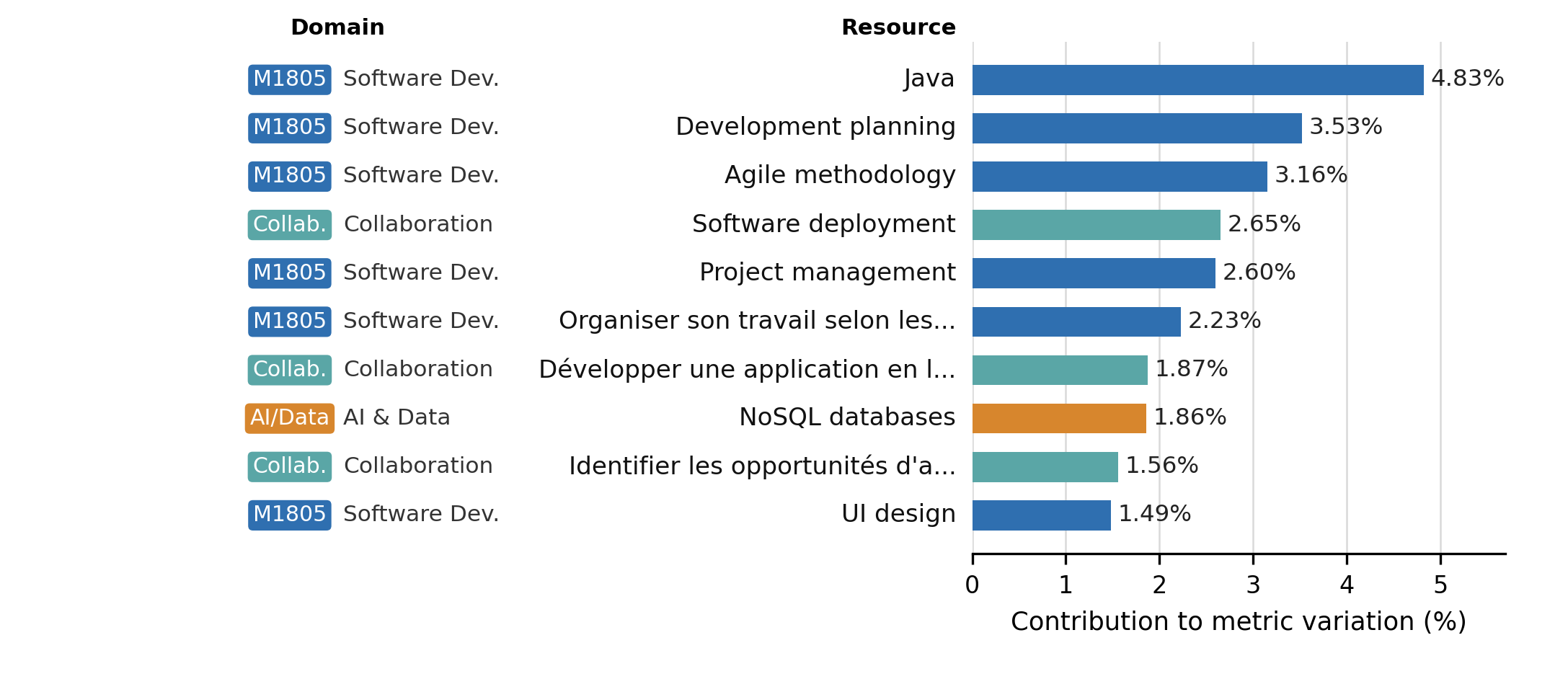}
    \caption{Representative resources (with their category) contributing most strongly to the weighted coverage variation between the 2022 and 2023 operational referentials.}
    \label{fig:hca_top_resources_weighted_coverage_2022_2023}
\end{figure}

\begin{figure}
    \centering
    \includegraphics[width=\linewidth]{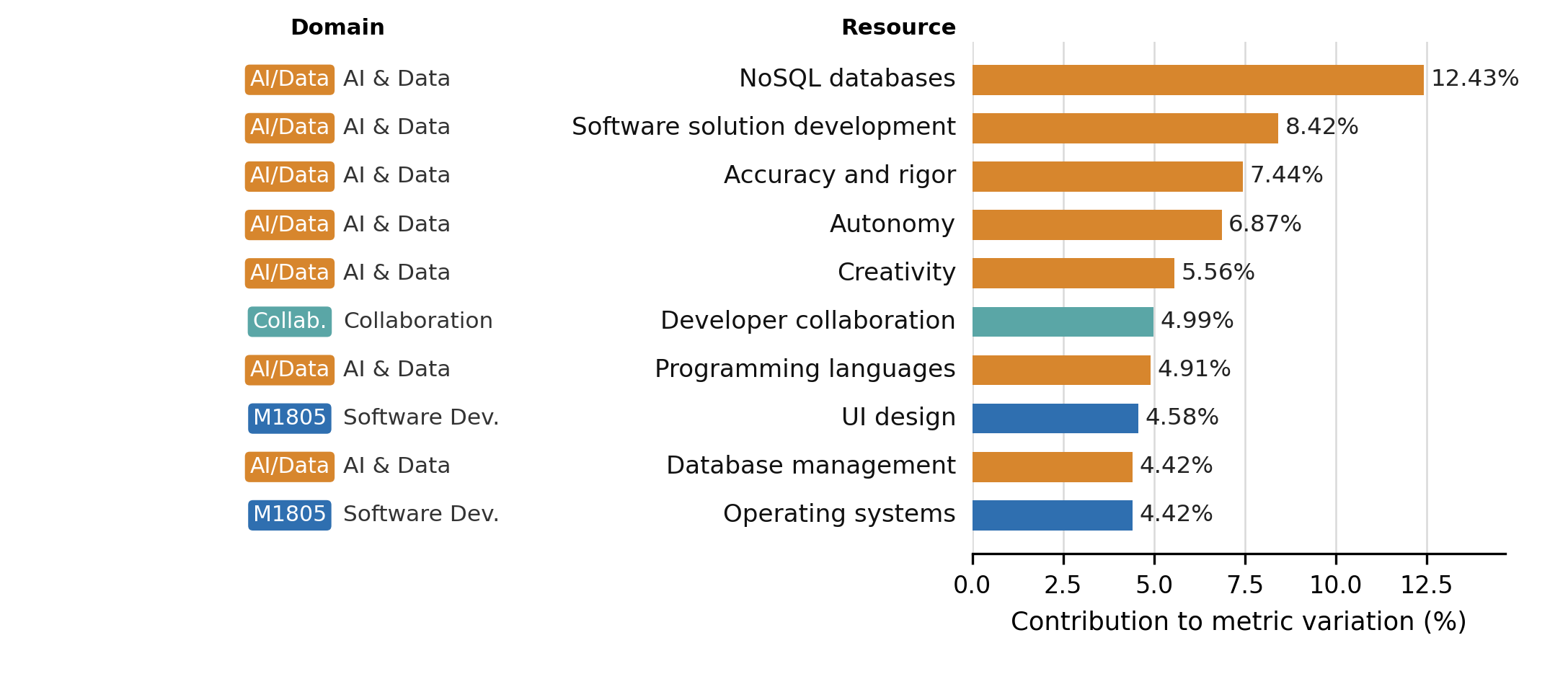}
    \caption{Representative resources (with their category) contributing most strongly to the importance-shift ($\Delta$) variation between the 2022 and 2023 operational referentials.}
    \label{fig:hca_top_resources_delta_2022_2023}
\end{figure}

\begin{table*}[ht!]
\centering
\caption{Dominant resource categories and representative resource transitions characterizing the longitudinal evolution of the operational referential.}
\label{tab:resource-transition-examples}
\renewcommand{\arraystretch}{1.2}
\begin{tabular}{p{1.8cm}p{3.3cm}p{5.3cm}p{5.3cm}}
\toprule
\textbf{Transition} &
\textbf{Dominant resource categories} &
\textbf{Representative appeared resources} &
\textbf{Representative disappeared resources} \\
\midrule

2022--2023 &
Software Development; Artificial Intelligence/Data &
IT and telecoms networks; Technical English; Team spirit; Analysis methods; Analyzing IT requirements &
Java; Agile methodology; Designing and managing a project; Deploying and integrating software, an information system or an application; Designing and implementing a skills development plan \\

\addlinespace

2023--2024 &
Software Development; Artificial Intelligence/Data; Communication/Collaboration &
Supporting and training clients on business applications or user interfaces; Justifying the choice of technologies to be adopted; Network capacity management; Monitoring the security of systems and networks; Web applications &
IT and telecoms networks; Python programming; Carrying out tests and experiments; Analysis methods; Analyzing IT requirements \\

\addlinespace

2024--2025 &
Software Development; Communication/Collaboration &
Networking and collaborating with professionals from a variety of disciplines; Carrying out tests and experiments; Proposing improvements to existing systems; Analyzing service quality; Managing game software versions &
Supporting and training clients on business applications or user interfaces; Network capacity management; Diagnosing faults in network installations; Optimizing data flows; Configuring business software and interfacing it with other applications \\
\bottomrule
\end{tabular}
\end{table*}

\begin{figure}[ht!]
    \centering
    \includegraphics[width=\linewidth]{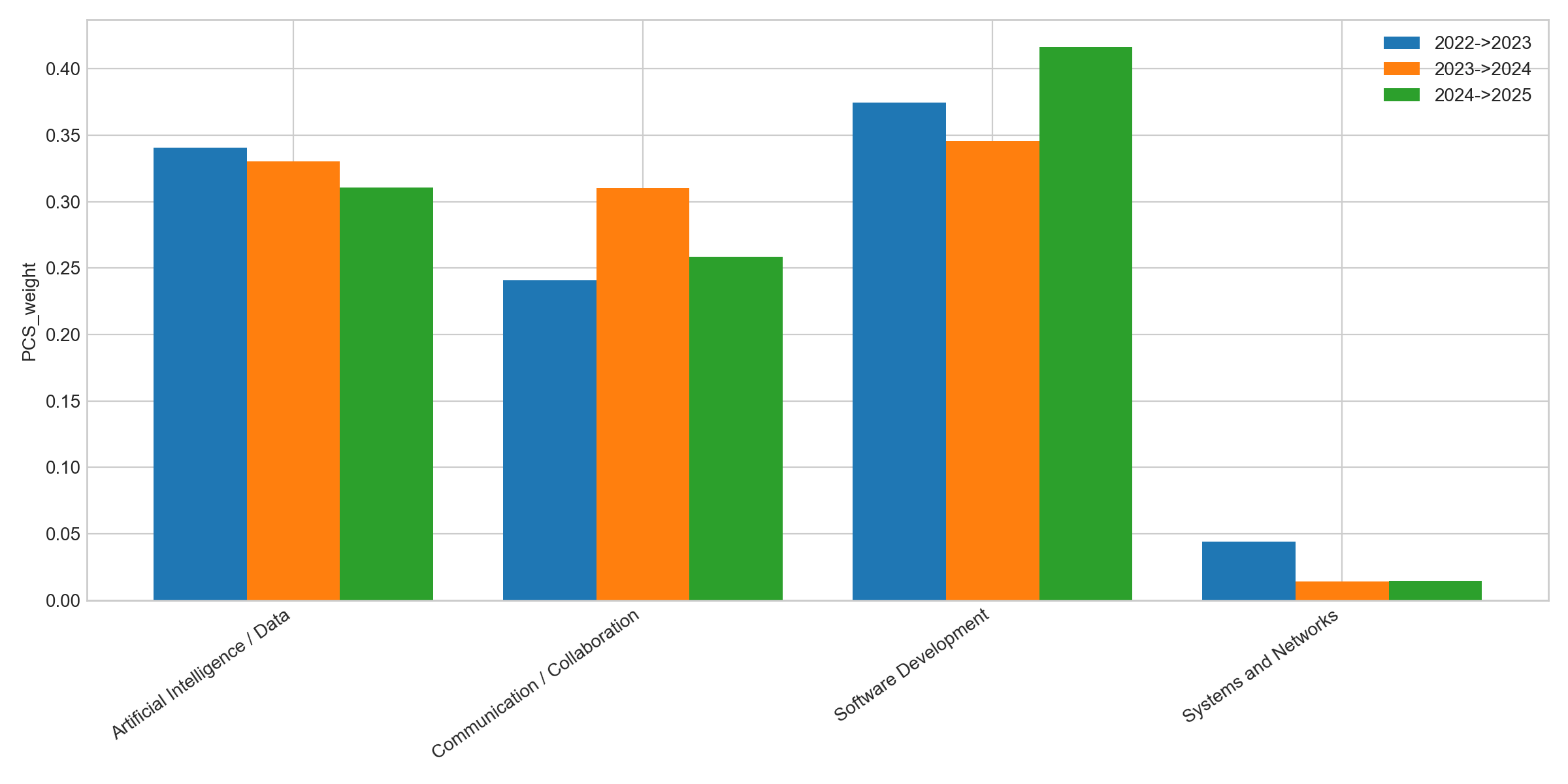}
    \caption{Resource Category Contribution Scores (RCCS) quantifying the contribution of each resource category to the longitudinal variations of the operational referential across yearly transitions. Higher values indicate categories responsible for a larger proportion of the observed alignment changes.}
    \label{fig:profile_contribution_score_by_transition}
\end{figure}

Table~\ref{tab:resource-transition-examples} reports representative examples of the competency resources appearing and disappearing across consecutive yearly transitions. Combined with the resource-turnover analysis (Fig.~\ref{fig:profile_appeared_disappeared_by_transition}) and the Resource Category Contribution Scores (Fig.~\ref{fig:profile_contribution_score_by_transition}), these examples explain the concrete competency modifications underlying the longitudinal alignment variations.

The following analyses progressively explain the decrease in alignment observed in 2023 from three complementary perspectives. We first identify the resource categories responsible for the variation, then examine how these changes are distributed across professional problem families, and finally identify the individual competency resources contributing most strongly to the observed differences.

\textbf{What characterizes the decrease in alignment observed in 2023?}

\begin{figure*}
    \centering
    \includegraphics[width=0.9\linewidth]{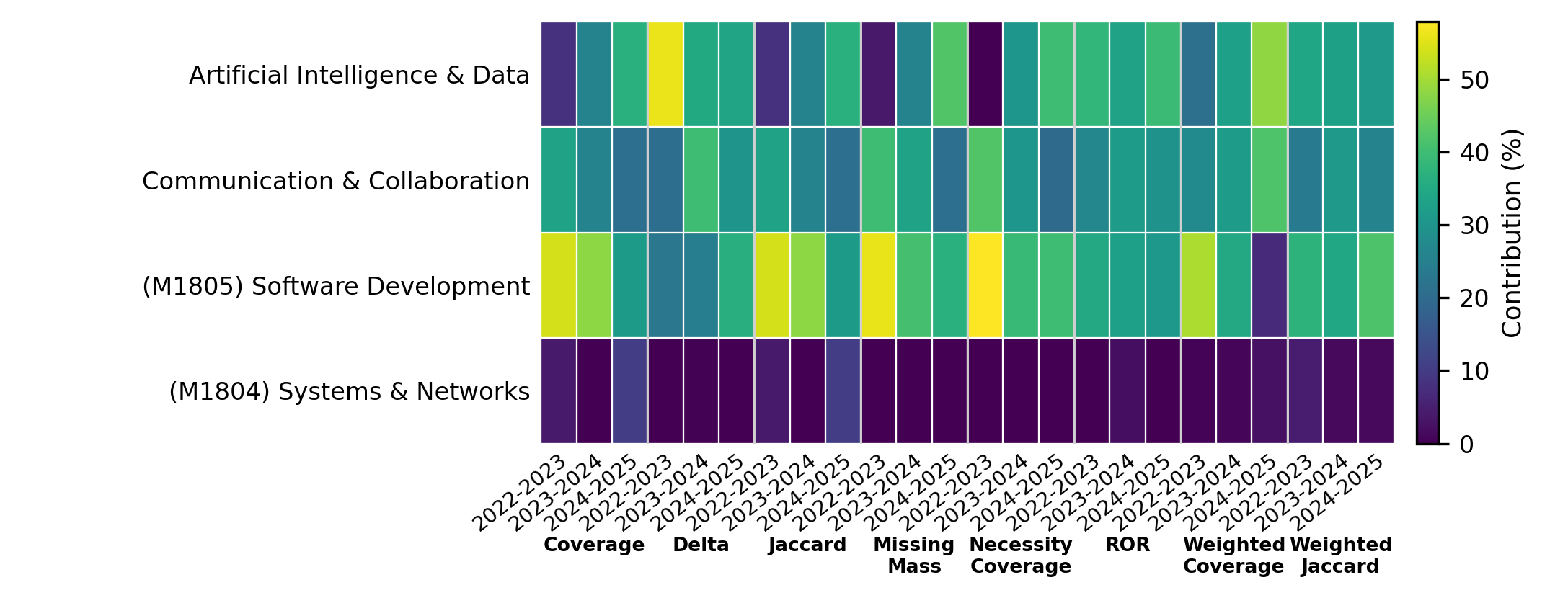}
    \caption{Contribution analysis heatmap showing the contribution of resource categories to the different longitudinal alignment metrics across yearly transitions.}
    \label{fig:hca_profile_contribution_heatmap}
\end{figure*}

The Resource Category Contribution Scores (Fig.~\ref{fig:profile_contribution_score_by_transition}) identify the resource categories responsible for these longitudinal variations. The 2022--2023 decrease in alignment is primarily associated with the {\it Software Development} and {\it Artificial Intelligence/Data} categories, whereas the {\it Systems and Networks} category contributes comparatively little to the observed changes. The contribution analysis (Figs.~\ref{fig:hca_problem_family_heatmap} and~\ref{fig:hca_profile_contribution_heatmap}) further shows that these variations are not equally distributed over the different resource categories and families of problems. For instance, as shown in Fig.~\ref{fig:hca_profile_contribution_heatmap}, resources in the {\it Systems and Networks} category contribute little to the variations of the alignment metrics, i.e., they remain similarly represented in the two compared CRs over time. This is confirmed by the low contribution of the {\it M1804} (Telecommunications network studies and development) family of problems to the evolution of the alignment metrics.

These resource-category and problem-family analyses identify where the observed alignment variations originate but do not indicate which individual competency resources are responsible. This finer level of interpretation is provided by the resource-level contribution analysis, which distinguishes the resources responsible for the different alignment metrics. The weighted coverage variation is primarily driven by software engineering resources such as \emph{Java}, \emph{Agile methodology}, \emph{Development planning}, and \emph{Project management} (Fig.~\ref{fig:hca_top_resources_weighted_coverage_2022_2023}). In contrast, the largest contributors to the importance shift are data-oriented and programming resources, including \emph{NoSQL databases}, \emph{Software solution development}, \emph{Programming languages}, and \emph{Database management}, together with transversal engineering competencies such as \emph{Accuracy and rigor}, \emph{Autonomy}, and \emph{Creativity} (Fig.~\ref{fig:hca_top_resources_delta_2022_2023}).

\textbf{Which competency resources changed?}

The resource turnover analysis provides concrete examples of the competency modifications underlying the observed alignment variations. Representative resources appearing and disappearing across consecutive yearly transitions are summarized in Table~\ref{tab:resource-transition-examples}. Between 2022 and 2023, for example, the operational referential no longer emphasizes resources such as \emph{Java}, \emph{Agile methodology}, and \emph{Designing and managing a project}, while introducing resources related to \emph{IT and telecoms networks}, \emph{Analysis methods}, and \emph{Analyzing IT requirements}. Similarly, the 2023--2024 transition introduces resources associated with \emph{Web applications}, \emph{Monitoring the security of systems and networks}, and \emph{Network capacity management}, whereas resources such as \emph{Python programming} and \emph{Carrying out tests and experiments} disappear from the reconstructed operational referential. These examples illustrate the nature of the observed resource turnover: the longitudinal evolution is characterized by successive restructurings affecting coherent groups of resources associated with software development, data-oriented technologies, networking, and collaboration.

\textbf{Did the longitudinal evolution primarily concern artificial intelligence and software-related competencies?}

The previous analyses identify {\it Software Development} and {\it Artificial Intelligence/Data} as the main drivers of the longitudinal evolution. The Resource Category Contribution Scores (Fig.~\ref{fig:profile_contribution_score_by_transition}) show that these categories contribute most strongly across the observation period, while the resource-level analyses (Figs.~\ref{fig:hca_top_resources_weighted_coverage_2022_2023} and~\ref{fig:hca_top_resources_delta_2022_2023}) indicate that the changes are mainly carried by software engineering and data-oriented resources.

\textbf{Overall interpretation.} The longitudinal variations do not result from isolated resource changes, but from successive restructurings of coherent resource categories, especially {\it Software Development} and {\it Artificial Intelligence/Data}. This explains the temporal evolution observed in the global alignment indicators.

\subsection{Reproducibility}
\label{sec:reproducibility}
To ensure reproducibility and facilitate independent verification of the reported results, all code and anonymized data used in the experiments have been made publicly available as a gitlab repository\footnote{\url{https://gitlab.imt-atlantique.fr/research/competences_framework}}.

\subsection{Robustness with respect to semantic alignment backends}
\label{sec:eval-robustness}
Although the proposed competency representation and analytical metrics are independent of the semantic alignment implementation, the operational pipeline relies on semantic embeddings to align competency resources extracted from job offers with those defined in the prescribed referential. It is therefore important to determine whether the reported longitudinal observations are stable with respect to the choice of embedding backend. To assess this aspect, the complete referential alignment pipeline was executed using several embedding models (llama3, all-miniLM, mistral-embed, qwen3, nomic-embed-text
) while keeping all remaining components of the architecture unchanged. For each embedding backend, the prescribed and operational competency referentials were reconstructed and the principal analytical indicators recomputed over the four-year observation period. The resulting indicator distributions were analyzed using coefficients of variation, variance decomposition, and mean pairwise Pearson and Spearman correlations between the yearly trajectories obtained with different embedding backends.
\begin{table*}[t]
\centering
\caption{Sensitivity of the principal analytical indicators to the semantic embedding backend.}
\label{tab:embedding-backend-robustness}
\renewcommand{\arraystretch}{1.12}
\scriptsize
\begin{tabular}{lrrrrrr}
\toprule
Indicator & CV (\%) & Year (\%) & Model (\%) & Year $\times$ Model (\%) & Pearson & Spearman \\
\midrule
Coverage & 5.783 & 85.923 & 7.838 & 6.239 & 0.930 & 0.933 \\
Jaccard & 5.673 & 85.047 & 7.528 & 7.425 & 0.917 & 0.893 \\
W-Coverage & 5.112 & 87.215 & 5.477 & 7.309 & 0.920 & 0.925 \\
W-Jaccard & 45.364 & 22.895 & 33.723 & 43.382 & 0.284 & 0.400 \\
$\Delta$ & 4.860 & 13.565 & 44.125 & 42.311 & 0.160 & 0.136 \\
NecCov & 4.988 & 87.854 & 5.192 & 6.954 & 0.923 & 0.893 \\
\bottomrule
\end{tabular}
\end{table*}
The Pearson and Spearman columns report the mean pairwise correlations between the yearly trajectories obtained with different embedding backends. Pearson evaluates the similarity of the numerical trajectories, whereas Spearman evaluates the consistency of their temporal ordering.

Table~\ref{tab:embedding-backend-robustness} shows that coverage-oriented indicators are robust with respect to the semantic embedding backend. Coverage, Jaccard similarity, weighted coverage, and necessity coverage exhibit low coefficients of variation, with more than 85\% of their observed variance explained by differences between yearly corpora rather than by the embedding model. Their high Pearson and Spearman correlations further indicate that the temporal evolution of these indicators remains consistent across the evaluated embedding backends.

In contrast, Weighted Jaccard and the mean importance shift ($\Delta$) exhibit a larger proportion of variance attributable to the embedding backend and its interaction with the observation year, together with lower trajectory agreement. This indicates that indicators relying on fine-grained resource weighting are more sensitive to the underlying semantic representation used during alignment. Nevertheless, the principal longitudinal conclusions derived from the coverage and necessity indicators remain stable across all evaluated semantic embedding backends, indicating that the reported trends reflect properties of the competency referentials rather than artifacts of a particular semantic representation. 

\section{Conclusion and perspectives}

This paper addressed a fundamental limitation of Competency-Based Approaches: the absence of a formal representation enabling quantitative comparison between heterogeneous competency referentials. To overcome this limitation, we introduced a formal representation grounded in the contextual and combinatorial nature of competences, from which analytical metrics for referential comparison can be derived. Building upon this formalization, we proposed a quantitative referential alignment architecture capable of transforming heterogeneous educational and occupational descriptions into a common representation suitable for contrastive analysis. The empirical evaluation demonstrates three complementary properties of the proposed architecture. First, the robustness analysis shows that the principal coverage- and necessity-based indicators remain stable across alternative semantic embedding backends, indicating that the main longitudinal observations are not artifacts of a particular semantic alignment implementation. Second, the architecture was successfully instantiated on multiple French RNCP competency referentials using the same construction and comparison pipeline, demonstrating its applicability across competency referentials exhibiting different structural characteristics and labor-market alignment profiles. Third, the longitudinal case study illustrates how the proposed analytical indicators make it possible to characterize the temporal evolution of curriculum--labor market alignment and identify the competency profiles, professional problem families, and representative competency resources responsible for the observed changes. Together, these complementary evaluations demonstrate the practical applicability, robustness, and interpretability of the proposed architecture. Although the study was conducted on the French RNCP/ROME ecosystem, neither the proposed competency representation nor the analytical framework depends on a particular educational system or semantic alignment implementation. The proposed formalism is intended to be applicable to any competency referential that can be represented as families of professional problems associated with competency resources. Future work will evaluate the architecture on additional competency ecosystems, investigate alternative semantic alignment techniques, and integrate learner-level data to jointly analyze prescribed competences, operational demand, and learning trajectories.

\bibliographystyle{plain} 
\bibliography{Reference} 

\begin{thebibliography}{10}

\bibitem{ceq2018insights}
{Cedefop (European Centre for the Development of Vocational Training)}.
\newblock Insights into skill shortages and skill mismatch: learning from
  cedefop’s european skills and jobs survey.
\newblock Technical Report 106, Publications Office of the European Union,
  2018.

\bibitem{dejours1998travail}
Christophe Dejours.
\newblock Le facteur humain.
\newblock {\em Revue Internationale de Psychosociologie}, 1998.
\newblock Available via HAL.

\bibitem{CC2020}
CC2020~Task Force.
\newblock {\em Computing Curricula 2020: Paradigms for Global Computing
  Education}.
\newblock Association for Computing Machinery, New York, NY, USA, 2020.

\bibitem{Gao2010GraphEditDistance}
Xinbo Gao, Bing Xiao, Dacheng Tao, and Xuelong Li.
\newblock A survey of graph edit distance.
\newblock {\em Pattern Analysis and Applications}, 13(1):113--129, 2010.

\bibitem{harzallah2005analysis}
Mounira Harzallah, Giuseppe Berio, and Fran{\c{c}}ois Vernadat.
\newblock Analysis and modeling of individual competencies: toward better
  management of human resources.
\newblock {\em IEEE Transactions on systems, man, and cybernetics-part A:
  systems and humans}, 36(1):187--207, 2005.

\bibitem{heller2013recent}
J{\"u}rgen Heller, Thomas Augustin, Cord Hockemeyer, Luca Stefanutti, and
  Dietrich Albert.
\newblock Recent developments in competence-based knowledge space theory.
\newblock {\em Knowledge spaces: Applications in education}, pages 243--286,
  2013.

\bibitem{CS2023}
Amruth~N. Kumar, Rajendra~K. Raj, Sherif~G. Aly, Monica~D. Anderson, Brett~A.
  Becker, Richard~L. Blumenthal, Eric Eaton, Susan~L. Epstein, Michael
  Goldweber, Pankaj Jalote, Douglas Lea, Michael Oudshoorn, Marcelo Pias, Susan
  Reiser, Christian Servin, Rahul Simha, Titus Winters, and Qiao Xiang.
\newblock {\em Computer Science Curricula 2023}.
\newblock Association for Computing Machinery, New York, NY, USA, 2024.

\bibitem{leplat2006activity}
Jacques Leplat.
\newblock The nature of work activity and its development.
\newblock {\em Ergonomics}, 2006.
\newblock Author manuscript available.

\bibitem{Mislevy2012ECD}
Robert~J. Mislevy, John~T. Behrens, Kristen~E. Dicerbo, and Levy Roy.
\newblock Design and discovery in educational assessment: Evidence-centered
  design, psychometrics, and educational data mining.
\newblock {\em Journal of Educational Data Mining}, 4(1):11--48, 2012.

\bibitem{nedelkoska2019skill}
Ljubica Nedelkoska, Frank Neffke, et~al.
\newblock Skill mismatch and skill transferability: review of concepts and
  measurements.
\newblock {\em Papers in Evolutionary Economic Geography}, pages 19--21, 2019.

\bibitem{oecd2019skills}
OECD.
\newblock Oecd skills strategy 2019: Skills to shape a better future.
\newblock Technical report, OECD Publishing, 2019.

\bibitem{paquette2007ontology}
Gilbert Paquette.
\newblock An ontology and a software framework for competency modeling and
  management.
\newblock {\em Journal of Educational Technology \& Society}, 10(3):1--21,
  2007.

\bibitem{Paquette2021CompetencyOntology}
Gilbert Paquette, Olga Marino, and Rim Bejaoui.
\newblock A new competency ontology for learning environments personalization.
\newblock {\em Smart Learning Environments}, 8(16), 2021.

\bibitem{sitthisak2009ontology}
Onjira Sitthisak and Lester Gilbert.
\newblock An ontology-based approach for competence modeling in e-learning.
\newblock {\em International Journal of Emerging Technologies in Learning},
  4(1), 2009.

\bibitem{Tardif2006}
Jacques Tardif.
\newblock {\em L’évaluation des compétences : Documenter le parcours de
  développement}.
\newblock Chenelière Education, 2006.

\end{thebibliography}
\end{document}